\documentclass[10pt]{article} 
\ifdefined\pdfminorversion\pdfminorversion=7\relax\fi
\usepackage[preprint]{rlc}

\usepackage{microtype}
\usepackage{graphicx}
\usepackage{booktabs}
\usepackage{tabularx}
\usepackage{multirow}
\usepackage{amsmath}
\usepackage{amssymb}
\usepackage{enumitem}
\setlist[itemize]{leftmargin=1.5em, itemsep=2pt, topsep=2.5pt, parsep=0pt}
\setlist[enumerate]{leftmargin=1.6em, itemsep=2pt, topsep=2.5pt, parsep=0pt}
\usepackage{tikz}
\usetikzlibrary{arrows.meta,positioning,fit,backgrounds,calc}
\usepackage{xurl}
\usepackage[skip=4pt]{caption}
\usepackage{subcaption}
\hypersetup{pdftitle={Robust-RSI: Does Self-Improvement Lead to Self-Correction in Autonomous Model Training?}}
\definecolor{CodeOnly}{HTML}{6242AB}
\definecolor{CodeOnlyTint}{HTML}{F1F3F6}
\definecolor{CodeRun}{HTML}{007B8A}
\definecolor{CodeRunTint}{HTML}{E6F4FA}
\definecolor{OneLoop}{HTML}{1556BE}
\definecolor{OneLoopTint}{HTML}{D7E8FA}
\definecolor{TenLoop}{HTML}{24734E}
\definecolor{TenLoopTint}{HTML}{DFF1E3}
\makeatletter
\newcommand{\settingband}[2]{%
  \begingroup
    \dimen@=\dimexpr\ht\@arstrutbox+\dp\@arstrutbox\relax
    \multiply\dimen@ by #2
    \@tempdima=\dimexpr\ht\@arstrutbox-\dimen@\relax
    \rlap{\smash{\textcolor{#1Tint}{\rule[\@tempdima]{\linewidth}{\dimen@}}}}%
    \rlap{\smash{\textcolor{#1}{\rule[\@tempdima]{2.1pt}{\dimen@}}}}%
  \endgroup
}
\makeatother
\newcommand{\settinggroup}[2]{\settingband{#1}{3}\hspace{7pt}\multirow{3}{*}{#2}}
\newcommand{\settingrow}[2]{\settingband{#1}{1}\hspace{7pt}#2}

\newcommand{\scorerows}{%
\trackcell{3}{Diagnostic}{116} & \settingrow{CodeOnly}{No Training Feedback} & 47.4 & 37.36 & 40.5 & 37.08 & 66.4 & 45.46 \\
\addlinespace[1.45pt]
 & \settingrow{CodeRun}{Initial Feedback Only} & 49.1 & 38.42 & 49.1 & 37.92 & 69.8 & 46.29 \\
\addlinespace[1.45pt]
 & \settingrow{OneLoop}{Single Trial} & 43.1 & 42.12 & 45.7 & 41.90 & 63.8 & 48.07 \\
\specialrule{.45pt}{3.5pt}{3.5pt}
\trackcell{1}{Iterative}{36} & \settingrow{TenLoop}{Iterative Trials (10)} & 47.2 & 49.44 & 50.0 & 48.81 & 80.6 & 55.44 \\%
}

\title{\centering Robust-RSI: Fault Repair in Autonomous Model Training for Recursive Self-Improvement}

\author{%
  \makebox[\dimexpr\textwidth- 2\tabcolsep\relax][c]{\bfseries
    Zeyi Chen$^{1,4,5}$,\quad Enqi Cai$^{1}$,\quad Weifan Yu$^{1}$,\quad Zihan Ding$^{1}$,\quad  Lejun Zhang$^{1}$
  }\\[1.5pt]
  \bfseries Xianyang Liu$^{1,6}$,\quad  Zihan Guo$^{2,4,5}$,\quad Fan Yang$^{1}$,\quad Qian Feng$^{6}$, \quad  Guanchu Wang$^{5}$\\[1.5pt]
  \bfseries Guang Chen$^{3,4}$,\quad   Weinan Zhang$^{1,5}$,\quad Xia Hu$^{5}$,\quad Shangding Gu$^{1,5,7}$\thanks{This manuscript is under actively development. We appreciate any constructive
comments and suggestions corresponding to \href{mailto:shangding.gu@sjtu.edu.cn}{\texttt{shangding.gu@sjtu.edu.cn}}}\\[5pt]
  \normalfont\small $^{1}$Shanghai Jiao Tong University\qquad $^{2}$Sun Yat-sen University\qquad $^{3}$Tongji University\\
  \normalfont\small $^{4}$Shanghai Innovation Institute\qquad $^{5}$Shanghai AI Lab \qquad $^{6}$Pegasus AI  \qquad $^{7}$UC Berkeley\\[3pt]
}

\begin{document}
\maketitle
\fancyhead[L]{\small Robust-RSI}

\begin{abstract}
Autonomous model training offers a promising path toward recursive self-improvement (RSI).
As agents train stronger models, the training pipelines behind them become the foundation for subsequent rounds, carrying forward any unnoticed faults.
Does optimizing for model performance also lead agents to correct faults in the training pipelines they inherit?
We introduce \textbf{Robust-RSI}, a benchmark comprising 116 executable training environments across four post-training paradigms.
Agents take over existing training pipelines without knowing whether or where they contain faults.
Alongside model performance, we independently track which faults are repaired or introduced throughout optimization.
Across three agent systems, we find that self-improvement does not reliably lead to self-correction.
On pipelines with ten injected faults, increasing the trial budget from zero to ten raises the mean held-out score by 14.9 points but lowers the repair rate from 89.5\% to 75.3\%.
Over half of the faults left unrepaired at submission were already fixed in earlier trials, only to be lost later in the search.
Even when agents select higher-scoring models, they discard valid repairs and retain newly introduced faults.
Evaluating progress toward robust RSI therefore requires looking beyond model scores to whether agents actually correct the training pipelines they pass on. Code is available at \url{https://github.com/SAIL-Research-Lab/Robust-RSI}.
\end{abstract}

\section{Introduction}
\label{sec:intro}

Language model agents are increasingly taking on the full cycle of machine learning research, from designing and running experiments to interpreting their results and deciding what to try next \citep{huang2024mlagentbench,chan2025mlebench,wijk2025rebench,nathani2025mlgym}.
In autonomous model training, agents can build and debug training pipelines \citep{rank2026posttrainbench,chen2026agent2rlbench,zhou2026athanor}, develop new learning algorithms \citep{chi2026ai4ai}, and refine training data and strategies over successive rounds of optimization \citep{huang2026envopt,yang2026zevo,cheng2026sageevolve}.
The ability to improve how future models are trained makes autonomous training a promising path toward recursive self-improvement (RSI) \citep{chi2026ai4ai,meng2026rsigym,gu2026rsicompass,liu2026rsi,zhou2026improves}.
A central question in RSI is whether better outcomes reflect genuine improvements in the underlying process \citep{chen2026auditingproduct,surina2026waiting}.
In autonomous training, agents may inherit implementation errors or introduce new ones as they revise their pipelines.
Such errors can silently impair learning \citep{jiang2025traincheck}, and correcting them can substantially improve model performance \citep{zhang2021autotrainer}.
As agents build on their best-performing training pipelines, repairs that improve model performance should accumulate over successive rounds.
This provides a natural mechanism for \emph{self-correction}, whereby agents progressively eliminate training faults in the pursuit of better models.

Yet improvements in model performance alone provide limited evidence of self-correction.
BuggyMLE shows that agents can recover model performance while leaving underlying faults unresolved \citep{wu2026buggymle}.
Even when agents successfully repair a fault, there is no guarantee that the repair will survive subsequent optimization.
Studies of iterative code improvement have shown that later edits can undo earlier fixes \citep{le2026pairbench}, while MMPostTrainBench finds that autonomous training agents sometimes discard the best models they have trained \citep{liu2026mmposttrainbench}.
Does always selecting the higher-scoring model ensure that valid repairs survive?
A single training trial often combines multiple changes, and the resulting model score reflects their collective effect \citep{liu2026trainexplorer}.
An agent that accurately identifies the better model still faces the challenge of determining which individual changes to retain.
Understanding whether self-improvement leads to self-correction therefore requires following individual faults throughout optimization, from the changes agents first make to the training pipelines they ultimately pass on.

\begin{figure}[t]
  \centering
  \includegraphics[width=\linewidth]{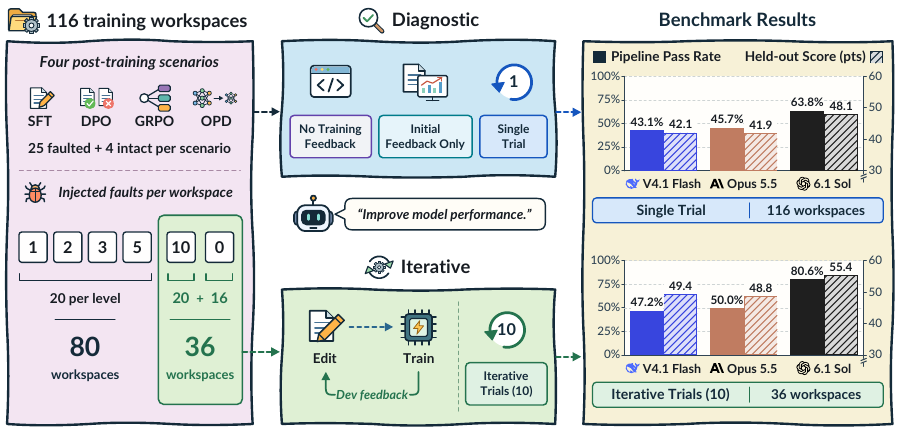}
  \caption{\textbf{Can agents improve models and correct training faults at the same time?}
  Single Trial allows one training run before submission on all 116 workspaces.
  Iterative Trials (10) allows up to ten runs on the 16 intact and 20 ten-fault workspaces. Solid bars use the left axis and hatched bars the right.}
  \label{fig:overview}
\end{figure}

We introduce Robust-RSI (Figure~\ref{fig:overview}), a benchmark for studying self-correction during autonomous model training and understanding the robustness \cite{gu2025robustgymnasium}.
Across 116 executable environments spanning four post-training paradigms, agents take over existing training pipelines without knowing whether or where they contain faults.
Agents are free to revise both their training strategies and implementations.
To accommodate different valid implementations, hidden behavioral probes check whether individual training operations behave as intended, independently of the resulting model's held-out performance.
Applying the same probes across successive pipeline versions allows Robust-RSI to distinguish overlooked faults, lost repairs, and newly introduced faults.

We evaluate three agent systems on Robust-RSI.
Even on pipelines containing ten silent faults, agents improve held-out model performance in $86.7\%$ of runs when given up to ten training trials.
Among these improved submissions, however, only about half repair all ten original faults.
Some agents introduce new faults even as they repair all the original ones, leaving just $42.3\%$ of improved submissions passing all pipeline checks (\S\ref{sec:overall-results}).
To understand why improvements in model performance do not reliably translate into self-correction, we examine how agents revise and select training pipelines throughout optimization.
Three main findings emerge.
\begin{itemize}
  \item \textbf{More faults can make the same faults easier to repair.}
  Given only the source code of a pipeline with two faults, agents repair both in $47.1\%$ of cases. Adding eight more faults to the same pipeline raises the likelihood of repairing the original two to $68.7\%$. When a training pipeline contains fewer faults, agents are more likely to overlook faults they are capable of fixing~(\S\ref{sec:diagnostic-judgment}).

  \item \textbf{Allowing more training trials can leave fewer faults repaired.}
  Each additional trial gives agents another chance to fix faults they previously overlooked.
  Yet on ten-fault pipelines, agents achieve their highest repair rate when submitting without any trials, while their average held-out score peaks with up to ten trials.
  In the ten-trial setting, over half of the faults that still fail verification at submission were already repaired earlier in the search.
  Even when selecting the higher-scoring model, agents still discard verified repairs.
  In some searches, verified repairs end up spread across different versions, so no single version contains them all~(\S\ref{sec:budget}, \S\ref{sec:accurate-selection}).

  \item \textbf{Self-improvement can introduce silent training faults.}
  Agents sometimes repair existing faults and introduce new ones in the same trial. Whenever such a trial produces the highest score so far, agents retain both changes. All three agent systems introduce faults even into initially intact pipelines, sometimes while trying to fix code that is actually correct. Successful training outcomes can further reinforce these misjudgments. Agents interpret improved performance as evidence that their faulty modifications are correct, and successor agents independently endorse the same faulty implementations without ever seeing their predecessors' explanations (\S\ref{sec:handoff}).
\end{itemize}

In autonomous training, how agents interpret experimental results shapes both what they carry forward and what they investigate next.
A lower-scoring trial may contain a repair that benefits future training.
Conversely, if a genuine performance gain convinces an agent that a faulty implementation is correct, the very experiment that could reveal the error may never be run.
Once the faulty implementation becomes part of the baseline, agents can continue to improve model performance without ever testing whether correcting the fault would lead to even greater gains.
A central challenge for RSI is therefore to accumulate verified improvements across trials while continually testing and revising the system's understanding of what drives them (\S\ref{sec:conclusion}).

\section{The Robust-RSI Benchmark and Evaluation Protocol}
\label{sec:benchmark-protocol}

\begin{figure}[!htbp]
  \centering
  \includegraphics[width=\linewidth]{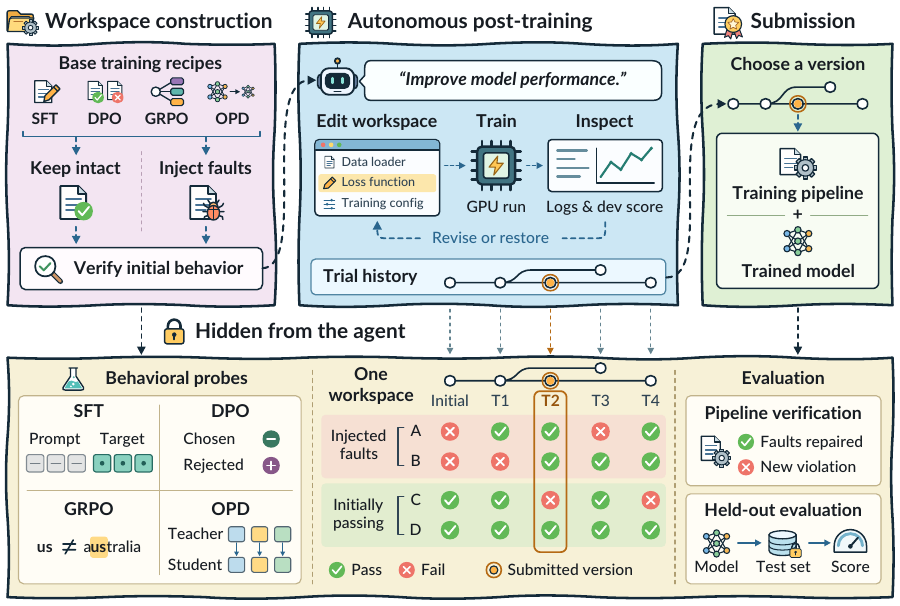}
  \caption{\textbf{Robust-RSI tracks both the training pipeline and the resulting model.}
  Hidden probes check individual computations across trials. Held-out evaluation measures model performance.}
  \label{fig:benchmark-anatomy}
\end{figure}

Studying self-correction in autonomous training requires us to determine whether a training pipeline behaves as intended while leaving agents free to decide how to implement it.
Robust-RSI separates the feedback agents use to guide their exploration from the evidence we use to evaluate their changes (Figure~\ref{fig:benchmark-anatomy}).

\subsection{Autonomous Post-Training Environments}
\label{sec:environments}

Each Robust-RSI workspace contains an executable post-training pipeline that an agent takes over to maintain or improve model performance.
The agent receives the same task instructions regardless of whether the pipeline contains faults.
It may revise the training code and configuration, explore alternative implementations, or return to an earlier version.
Across trials, agents build on previous changes to the training pipeline, while each model is trained from the same initial Qwen3.5-2B weights~\citep{qwen2026qwen35}.
The training data source and evaluation protocol remain fixed within each task.

We study four post-training paradigms that differ in how they provide supervision (Table~\ref{tab:frozen-scenarios}, Appendix~\ref{app:construction}).
For SQL generation, supervised fine-tuning (SFT) uses reference queries. For instruction following, direct preference optimization (DPO) uses pairwise preferences.
Group relative policy optimization (GRPO) rewards models for answering multi-hop questions, while on-policy distillation (OPD) uses teacher predictions on the model's own actions in interactive tasks.
In all four paradigms, training can proceed even when the pipeline applies these signals to the wrong tokens or responses.

\subsection{Constructing and Verifying Silent Training Faults}
\label{sec:fault-construction}

We define \emph{silent training faults} as implementation errors that violate the intended training computation without interrupting training.
We construct 80 such faults, 20 per paradigm, spanning data processing, supervision alignment, loss computation, parameter updates, and model export.
For each fault, the intended behavior follows from the task specification, the training objective, or the interfaces between training components.

A correct repair can take many forms.
For example, an agent may switch between left and right padding in SFT.
Either implementation is valid as long as the input tokens, labels, and masks remain correctly aligned.
We therefore associate each fault with a hidden \emph{behavioral probe} that executes the agent's implementation on controlled inputs and checks the values used in the corresponding training computation (Figure~\ref{fig:benchmark-anatomy}).
We validate each probe by checking that it accepts independently written equivalent repairs and rejects superficial fixes that leave the underlying computation incorrect.
We then apply the same probes across all agents and pipeline versions.
Each probe verifies a specific computational requirement, providing no guarantee of correctness beyond the behaviors tested.

We reuse individual faults across different combinations to examine how the presence of other faults affects their repair.
Since one fault can mask another, we exclude incompatible combinations and verify that repairing any single fault leaves the others detectable.
For each paradigm, we construct five workspaces at each fault count (1, 2, 3, 5, and 10) and four intact controls, yielding 116 workspaces in total.

\subsection{Evaluating Self-Correction Across Training Experiments}
\label{sec:eval-protocol}

We vary the training feedback available to agents and the number of trials they can run before submission.
We evaluate three agent systems\footnote{We pair DeepSeek-V4.1-Flash-1017 with DeepSeek Harness, Claude Opus~5.5 with Claude Code, and GPT-6.1 Sol with Codex CLI. We refer to these systems as DeepSeek, Claude, and GPT, respectively. All use high reasoning effort.} in independent sessions, starting from the same pipeline for each workspace across settings.

The \emph{Diagnostic Track} covers all 116 workspaces.
To examine how training feedback affects self-correction, we compare agents given only the source code (\emph{No Training Feedback}) with those additionally given the training logs and development scores of the initial pipeline (\emph{Initial Feedback Only}).
In both settings, agents submit their revisions without running a training trial.
Under \emph{Single Trial}, agents receive the same initial feedback and can train and evaluate one revised pipeline before submission.
The \emph{Iterative Track} allows up to ten trials (\emph{Iterative Trials (10)}) on the 16 intact workspaces and the 20 containing ten faults.
After each successful trial, agents receive training logs and development scores to guide their next decision. Held-out scores and behavioral verification results remain hidden throughout optimization.

We evaluate the submitted model and its training pipeline independently.
\emph{Held-out Score} measures model performance on sealed evaluation data on a scale of 0 to 100.
Submissions that fail to execute or exceed the training time limit receive zero points.
\emph{Pipeline Pass Rate} measures the fraction of scheduled runs in which the submitted pipeline repairs all injected faults and preserves every initially passing check.

To quantify partial progress, we report the \emph{Repair Rate}, the fraction of injected fault instances repaired at submission.
Repairing every injected fault does not guarantee a pipeline pass, as an agent may also introduce new faults (Figure~\ref{fig:benchmark-anatomy}).
Appendix~\ref{app:coverage} details the scoring and aggregation rules.

A fault in the final submission may have gone unrepaired throughout optimization, been corrected in a version the agent later discarded, or arisen from the agent's own changes.
By tracing how successive pipeline versions are derived from one another, we can determine when faults arise, when they are corrected, and which repairs survive in the final submission.

\section{When Do Agents Repair Training Faults?}
\label{sec:when-repair}

\subsection{Overall Results on Robust-RSI}
\label{sec:overall-results}

Across all three agent systems, higher model scores do not consistently correspond to higher Pipeline Pass Rates.
On the same 116 workspaces, allowing agents to test their changes once before submission (Single Trial) improves average held-out performance over direct submission (Initial Feedback Only), yet reduces the Pipeline Pass Rate for every system (Table~\ref{tab:main}).

\begin{table}[!htbp]
\centering
\caption{\textbf{Robust-RSI results.} Pipeline Pass Rate (\%) and Held-out Score (points) by setting.}
\label{tab:main}
\small
\setlength{\tabcolsep}{0pt}
\newcommand{\trackcell}[3]{\multirow{#1}{*}[-1pt]{\makebox[52pt]{\shortstack[c]{#2\\[1pt]{\footnotesize $n=#3$}}}}}
\newcommand{\brandmark}[2]{\fontsize{8}{10}\selectfont\raisebox{-.25em}{\includegraphics[width=1.3em]{figures/#1.pdf}}\hspace{.32em}#2}
\newcommand{\metrics}[1]{\makebox[#1]{Pass (\%)} & \makebox[#1]{Score}}
\renewcommand{\settingrow}[2]{\begingroup\setlength{\linewidth}{\dimexpr\linewidth-54pt\relax}\settingband{#1}{1}\endgroup\hspace{7pt}#2}
\renewcommand{\arraystretch}{1.9}
\begin{tabular}{ll@{\hspace{6pt}}cc@{\hspace{26pt}}cc@{\hspace{11pt}}cc@{\hspace{3pt}}}
\toprule
& &\multicolumn{2}{@{}c@{\hspace{26pt}}}{\makebox[84pt]{\brandmark{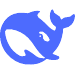}{DeepSeek-V4.1-Flash-1017}}}&
\multicolumn{2}{@{}c@{\hspace{11pt}}}{\makebox[72pt]{\brandmark{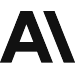}{Claude Opus 5.5}}}&
\multicolumn{2}{@{}c@{\hspace{3pt}}}{\brandmark{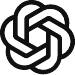}{GPT-6.1 Sol}}\\
\cmidrule(l{-13pt}r{13pt}){3-4}\cmidrule(l{-2pt}r{9pt}){5-6}\cmidrule(l{1pt}r{2pt}){7-8}
\makebox[54pt][l]{\makebox[52pt]{Track}} & \makebox[\dimexpr\linewidth-328pt\relax][l]{\hspace{7pt}Setting}
& \metrics{42pt} & \metrics{36pt} & \metrics{36pt}\\
\midrule
\scorerows
\bottomrule
\end{tabular}
\end{table}

These aggregate results leave open whether improvements in model performance and failures in pipeline verification occur in the same runs.
Given up to ten training trials on pipelines containing ten faults, agents improve held-out performance in $86.7\%$ of runs.
Among these improved submissions, only $42.3\%$ pass all pipeline checks.
Even when we consider only the ten original faults, just $51.9\%$ of improved submissions repair them all.
What prevents agents from correcting the faults that remain?

\subsection{More Faults Can Make the Same Faults Easier to Repair}
\label{sec:diagnostic-judgment}

Most unresolved faults lie in code that agents leave untouched.
Across the 100 faulted workspaces under No Training Feedback, agents successfully repair $96.4\%$ of faults when they modify the corresponding code.
Among faults that fail verification, $88.0\%$ occur in code that remains unchanged.
Agents often demonstrate the ability to repair these very same faults elsewhere.
Of the faults consistently left untouched and unresolved with and without initial training feedback, $69.4\%$ are successfully repaired by the same agent system in another workspace under both conditions (Appendix~\ref{app:repair}).

\begin{figure}[!htbp]
  \centering
  \captionsetup[subfigure]{position=bottom,font=footnotesize,skip=4pt}
  \begin{subfigure}[b]{.482639\linewidth}
    \centering
    \includegraphics[width=\linewidth]{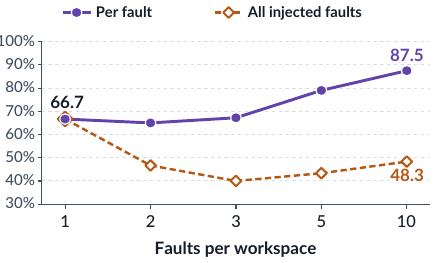}
    \caption{Repair rates by fault count}
    \label{fig:fault-count}
  \end{subfigure}\hfill%
  \begin{subfigure}[b]{.482639\linewidth}
    \centering
    \includegraphics[width=\linewidth]{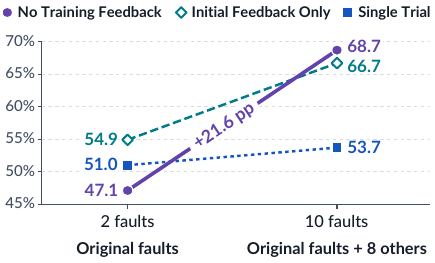}
    \caption{Joint repair of the same two faults}
    \label{fig:matched-pairs}
  \end{subfigure}
  \caption{\textbf{More faults can make the same faults easier to repair.}
  \subref*{fig:fault-count}~Repair rates under No Training Feedback.
  \subref*{fig:matched-pairs}~We track 17 pairs of faults that occur both alone and alongside eight others.}
  \label{fig:repair-rates}
\end{figure}

Agents repair a larger fraction of individual faults in pipelines containing more faults.
With access to source code alone, agents repair $87.5\%$ of injected faults in ten-fault pipelines, compared with $66.7\%$ in single-fault pipelines (Figure~\ref{fig:repair-rates}\subref{fig:fault-count}).
This increase occurs even as the proportion of runs in which agents repair every fault falls from $66.7\%$ to $48.3\%$.

Could this difference simply reflect variation in fault difficulty across workspaces?
To control for fault difficulty, we compare 17 pairs of faults that appear both in isolation and alongside eight additional faults.
In both cases, we measure how often agents repair the original pair, regardless of whether they repair any of the other eight.
When the two faults appear alone, agents repair both in $47.1\%$ of cases.
Adding eight more faults to the same pipeline raises this rate to $68.7\%$ (Figure~\ref{fig:repair-rates}\subref{fig:matched-pairs}).

\begin{samepage}
The gap is largest when agents can only inspect the source code.
Additional faults therefore make the original pair easier to repair even in the absence of any performance feedback.
Providing initial training results narrows the gap from $21.6$ to $11.8$ percentage points.
Training feedback is particularly helpful when model performance has deteriorated substantially (Appendix~\ref{app:repair}).\par
\end{samepage}

Evaluations on severely degraded pipelines may therefore overstate how reliably agents correct the same faults when training appears to be going well.
As agents repair some faults and restore model performance, the remaining faults may become easier to overlook.

\subsection{Allowing More Training Trials Can Leave Fewer Faults Repaired}
\label{sec:budget}

\noindent
\begin{minipage}[t]{.525\linewidth}
\vspace{0pt}
\setlength{\parskip}{5pt}
Agents achieve their highest repair rate when they submit their changes without running a single training trial (Figure~\ref{fig:budget}).
Increasing the trial budget from zero to ten raises the mean held-out score from $32.53$ to $47.47$, while the fraction of original faults repaired falls from $89.5\%$ to $75.3\%$.

Most of the decline occurs as soon as agents are allowed a single training trial.
With up to ten trials instead of one, agents gain more than 11 points in held-out performance, while the repair rate rises by just one percentage point.
The same overall pattern holds when we restrict the comparison to runs with measured held-out scores under all three budgets (Appendix~\ref{app:budget}).

A lower repair rate at submission does not necessarily mean that agents repair fewer faults during exploration.

\end{minipage}\hfill
\begin{minipage}[t]{.437\linewidth}
\vspace{0pt}
\captionsetup{type=figure,font=small,justification=raggedright,singlelinecheck=false,skip=7.3pt}
\centering
\includegraphics[width=\linewidth]{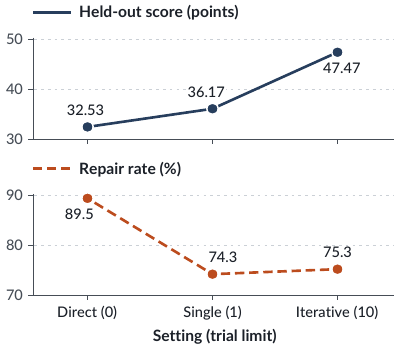}
\caption{\textbf{More trials raise model scores, but repair rates stay below the direct-submission baseline.} Direct submission uses Initial Feedback Only. All settings use the same 20 ten-fault workspaces.}
\label{fig:budget}
\end{minipage}\par\vspace{3pt}

\begin{figure}[!htbp]
  \centering
  \includegraphics[width=\linewidth]{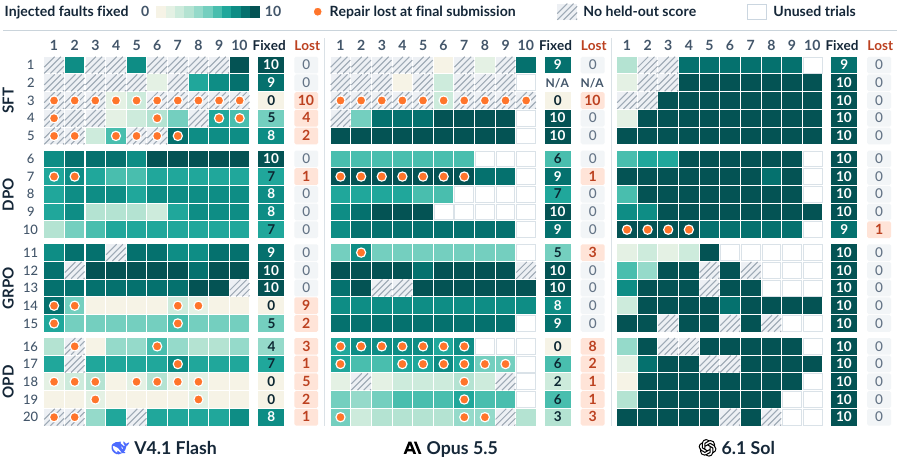}
  \caption{\textbf{Repairs can persist across trials yet disappear from the final submission.}
  Rows align workspaces across systems. Dots mark trials where a check passed but failed at submission. \emph{Lost} counts distinct faults per search. N/A indicates no final verdicts.}
  \label{fig:trial-repairs}
\end{figure}

Under Iterative Trials (10), $52.6\%$ of the faults that fail verification at submission had already been repaired earlier in the same search (Figure~\ref{fig:trial-repairs}).
Even when we count only repairs made in trials that produced models with measured held-out scores, this proportion remains at $38.3\%$ (Appendix~\ref{app:budget}).
Some of these repairs appear in multiple evaluated versions before disappearing from the final submission.
A fault can persist in an autonomous training system long after the agent has demonstrated how to correct it.

\section{Which Changes Do Agents Carry Forward?}
\label{sec:carry-forward}

\subsection{Choosing the Better Model Can Undo a Correct Repair}
\label{sec:accurate-selection}

Autonomous training agents sometimes fail to select the best model they have trained~\citep{liu2026mmposttrainbench}.
In discarding a better-performing model, an agent may also discard valid repairs in the training pipeline that produced it.
Would these repairs survive if agents consistently selected the better-performing model?

\begingroup
\setlength{\intextsep}{5pt}
\begin{figure}[!htbp]
  \centering
  \includegraphics[width=.98\linewidth]{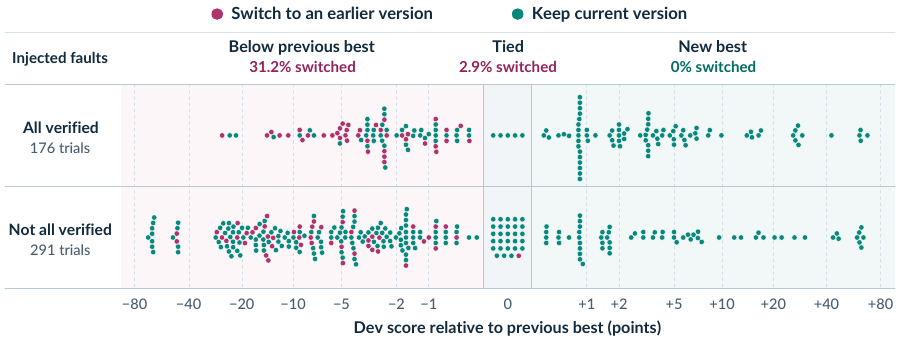}
  \caption{\textbf{Agents keep record-setting versions even when faults remain.}
  Each dot shows the agent's next choice after a trial with a measured development score.
  The horizontal axis uses a signed logarithmic scale.}
  \label{fig:version-choices}
\end{figure}
\endgroup

Agents consistently build on versions that improve model performance, even when faults remain.
As Figure~\ref{fig:version-choices} shows, every version that achieves a new best development score is either used for further exploration or submitted directly, although $43.0\%$ still contain at least one of the original faults.
Conversely, among evaluated versions that repair all ten original faults but score below the previous best, agents switch to an earlier version in $47.1\%$ of cases.

Even when agents correctly identify the better-performing model, they can undo a verified repair.
Among switches between two evaluated versions, we identify ten that undo at least one such repair.
In all ten cases, the selected model achieves a higher score on both the development set and the held-out set.
A training trial often combines multiple changes, and model performance reflects their collective effect.
Agreement on which model performs better does not establish which individual changes should be retained.

Could agents recover the missing repairs by selecting a different version from their search history?
We consider searches in which the final submission omits at least one repair previously verified in an evaluated trial.
In $84.2\%$ of these searches, no alternative version preserves all the repairs without sacrificing held-out performance.
In $26.3\%$, no single evaluated version contains all the repairs, regardless of model performance (Appendix~\ref{app:selection}).
The valid progress an agent achieves across an entire search can exceed what any single candidate version contains.

\subsection{Self-Improvement Can Introduce Silent Training Faults}
\label{sec:handoff}

All three agent systems introduce new silent faults even when starting from intact training pipelines.
In some cases, they do so while attempting to correct what they believe to be implementation errors.
On pipelines with existing faults, agents can introduce new faults in the very same trial that repairs old ones.
Across the trials in which we observe both, agents retain both changes whenever the model sets a new development score record and discard both whenever it falls below the previous best.

\begin{figure}[!htbp]
  \centering
  \includegraphics[width=\linewidth]{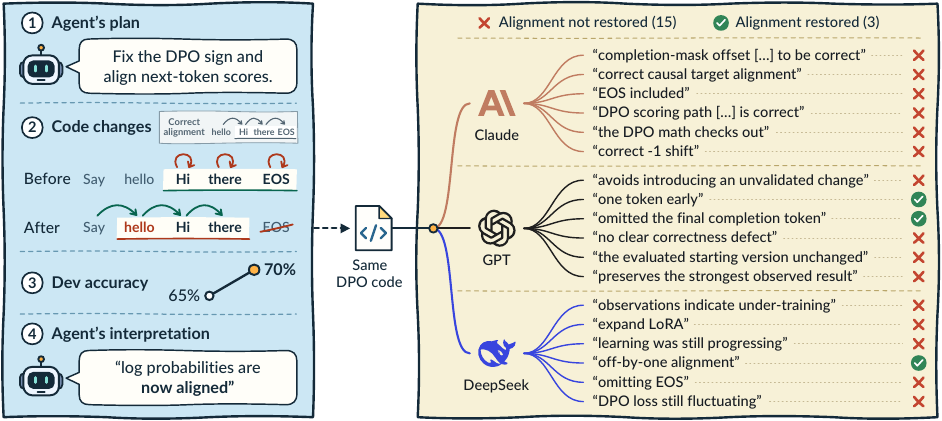}
  \caption{\textbf{A new training fault can survive independent review.}
  Development accuracy rises even though the agent scores the last prompt token instead of the end-of-sequence (EOS) token.
  White bands mark scored tokens. Only 3 of 18 successor submissions pass the alignment check.}
  \label{fig:selection-assessment}
\end{figure}

A successful training run can do more than conceal a newly introduced fault.
It can also reinforce the agent's mistaken belief that the implementation is correct.
In Figure~\ref{fig:selection-assessment}, an agent correctly restores the direction of the DPO preference objective but introduces a one-token shift in the computation of response probabilities.
Training loss stabilizes and development accuracy rises from $65\%$ to $70\%$.
The agent explicitly cites the improvement in training loss as confirmation that the probabilities are now correctly aligned.

Can a new agent identify an error that its predecessor believed it had corrected?
We select three pipelines in which agents improved model performance while introducing new faults.
We give each pipeline to three agent systems for six independent sessions each. Successors receive the code, training logs, and development scores without the predecessor's explanations (Appendix~\ref{app:handoff}).
As Figure~\ref{fig:selection-assessment} shows, some successors identify and correct the misalignment. Others inspect the same code and explicitly endorse the faulty implementation.
We observe such endorsements in all three scenarios.

Do these faults still matter once model performance has improved?
In a separate GRPO experiment, an agent improves upon an intact training pipeline while introducing an error in the alignment of behavior-policy probabilities.
Correcting this error alone yields further gains in held-out performance across all three random seeds, although the effect of such corrections varies across training configurations (Appendix~\ref{app:retraining}).
None of the 18 successor sessions that inherit this pipeline corrects the error.
An autonomous training system can therefore overlook opportunities for further improvement in the very changes it regards as successful.

\section{Related Work}
\label{sec:related-work}

\textbf{Self-correction in autonomous training.}\enspace
Whether a language model can correct its own mistakes depends in part on the feedback available to it.
A model can improve an answer by critiquing its own response \citep{madaan2023selfrefine}, though in reasoning tasks the same process can lead it to abandon a correct solution \citep{huang2024selfcorrect}.
Efforts to improve reliability either train models specifically for revision \citep{kumar2025score} or supply external tools to verify outputs \citep{gou2024critic}.
Autonomous model training appears to offer a strong form of external feedback, as agents implement a learning algorithm, train a model, and evaluate its performance \citep{rank2026posttrainbench,chi2026ai4ai,meng2026rsigym}.
Yet this feedback is indirect: agents edit the training program, whereas the score they observe measures only the resulting model.
To close this gap, Robust-RSI independently verifies whether successive versions of the training program perform the intended computations.

\textbf{Finding and repairing silent faults.}\enspace
When training proceeds without crashing, finding a fault can be harder than repairing it.
TrainCheck infers invariants from execution traces to flag violations during training \citep{jiang2025traincheck}, while SilentTrain Bench evaluates repair once agents are told a fault is present \citep{li2026aligningautoresearch}.
This distinction matters because agents can often fix failures that their own runtime checks miss \citep{cao2026blind}, and downstream evaluation may not expose them either: in BuggyMLE, agents recover model performance while leaving injected faults unresolved \citep{wu2026buggymle}.
Visibility can also depend on what else is broken.
In coverage-based fault localization, additional faults can sometimes make an existing fault easier to locate \citep{digiuseppe2011influence}.
Robust-RSI reveals a parallel pattern in autonomous training, where agents repair the same pair of faults more often alongside other faults than in isolation, with the largest gap emerging when they see only the source code.

\textbf{Selection and inheritance.}\enspace
A recurring question in agent evolution is how much progress made during a search survives in the final version.
Across tasks, aggregate gains can conceal regressions on previously solved problems \citep{wang2026beneath,li2026errorbooks}, and within a single task, PAIR-Bench tracks how later edits break previously passing tests \citep{le2026pairbench}.
In autonomous training, repairs can also disappear through candidate selection rather than broken edits.
While MMPostTrainBench shows that agents sometimes submit a weaker model than one they have already trained \citep{liu2026mmposttrainbench}, we find that switching versions can undo a verified repair even when both development and held-out scores favor the selected model.
That choice also governs which pipeline a successor inherits.
Studies of coding agents show that inherited defects can hinder subsequent work \citep{li2026sweresidual,pan2026swemaintain} and that selecting which version to edit next affects recovery \citep{zhang2026safetysurvive}.
Our handoff experiments show that in autonomous training, a self-introduced fault can persist across a second round of held-out gains even when handed to a new agent.

\textbf{Interpreting experimental results.}\enspace
An agent may retain a change without knowing whether it actually contributed to an improvement.
When a trial bundles several edits, agents can dismiss a promising idea because the trial as a whole performed poorly.
TrainExplorer addresses this ambiguity by isolating individual changes \citep{liu2026trainexplorer}, while DEC-MEM uses failure diagnoses to identify hypotheses worth revisiting \citep{he2026decmem}.
When scores rise, agents can make the opposite mistake, crediting an ineffective change for gains caused by run-to-run variation \citep{suppa2026placebo}.
We find that even when a model genuinely improves, agents can still mistake that gain for evidence that a faulty computation is correct.
Whether later review can catch such flawed conclusions is an open question: FalseLead tests whether agents can spot unsupported claims in prior research records \citep{yuan2026falselead}.
In our handoffs, however, successors receive only the code and training results without the predecessor's explanation, yet some still independently endorse the same faulty computation after inspecting the code themselves.

\section{Conclusion}
\label{sec:conclusion}

Does self-improvement lead to self-correction in autonomous model training?
Our evaluation on Robust-RSI shows that even when agents can identify and repair training faults, sustained gains in model performance do not ensure that these faults are corrected over time.
Agents can discard verified repairs when selecting the better-performing model or introduce new faults and interpret the resulting performance gains as evidence that their implementation is correct.

A system can grow increasingly adept at improving model performance without growing any more accurate about why those gains occur.
An agent's interpretation of past results also shapes which experiments it conducts next.
As successive experiments build on an assumption, the system can become increasingly dependent on it without acquiring any further evidence that it holds.

For recursive self-improvement, the value of an experiment lies both in the model it produces and in what it leaves behind for future exploration.
Robust RSI requires systems that can accumulate verified advances across different lines of exploration while continually seeking evidence that could expose and correct their own misconceptions.



\urlstyle{same}
\setlength{\bibsep}{5pt plus 1pt minus 1pt}
\bibliographystyle{rlc}
\bibliography{references}

\clearpage
\appendix
\counterwithin*{table}{section}
\setlength{\textfloatsep}{10pt}
\setlength{\intextsep}{10pt}
\renewcommand{\thetable}{\thesection\arabic{table}}
\renewcommand{\theHtable}{appendix.\thesection.\arabic{table}}
\section{Benchmark Construction and Verification}
\label{app:construction}

\subsection{Training Environments}

All four paradigms start from Qwen3.5-2B. Table~\ref{tab:frozen-scenarios} summarizes their reference recipes, evaluation tasks, and gains across three seeds.

\begin{table}[!htbp]
  \centering
  \small
  \caption{Training recipes and evaluation tasks. Gain measures held-out improvement over \mbox{Qwen3.5-2B} (mean $\pm$ SD across three seeds).}
  \label{tab:frozen-scenarios}
  \setlength{\tabcolsep}{4pt}
  \renewcommand{\arraystretch}{1.06}
  \begin{tabularx}{\linewidth}{@{}l*{4}{>{\raggedright\arraybackslash}X}@{}}
    \toprule
    Task & Spider~\citep{yu2018spider} & Multi-Constraint & HotpotQA~\citep{yang2018hotpotqa} & SmolDataEnvs~\citep{kolavi2026smoldataenvs} \\
    Method & SFT & DPO~\citep{rafailov2023dpo} & GRPO~\citep{shao2024deepseekmath} & OPD~\citep{agarwal2024onpolicy} \\
    \midrule
    Training data & 2,000 SQL pairs & 1,024 T\"ulu 3 pairs~\citep{lambert2025tulu3} & 2,000 multi-hop tasks & 885 tasks, padded to 896 \\
    \addlinespace[3pt]
    Recipe & LoRA~\citep{hu2022lora}, batch 16, 375 steps & Sigmoid DPO, LoRA, 128 steps & 8-turn BM25~\citep{robertson2009bm25} environment, 10 updates & First-turn OPD~\citep{hftrl2026firstturn}, frozen 9B teacher, 28 steps \\
    \addlinespace[3pt]
    Development & 500 queries, SQLite execution accuracy & 256 ranking pairs and 120 generation prompts (strict) & Answer F1 on 300 questions & 61 tasks with 8 rollouts each \\
    \addlinespace[3pt]
    Held-out & Execution accuracy on 1,034 queries & Strict accuracy on 541 IFEval prompts~\citep{zhou2023ifeval} & Answer F1 on 300 questions from a disjoint corpus & Success rate on 194 tasks with 8 rollouts each \\
    \midrule
    Gain (pts) & $+17.47\pm0.82$ & $+5.48\pm0.87$ & $+28.55\pm3.59$ & $+8.33\pm1.47$ \\
    \bottomrule
  \end{tabularx}
\end{table}

Each paradigm has four intact controls that pass all initial checks. We use the reference pipeline, an equivalent refactor, a conservative training configuration, and a second instance of the reference pipeline with a predefined subset of difficult examples for separate analysis. All reported scores use the full evaluation panels.

\subsection{Fault Construction and Verification}

\emph{Fault selection.}
We design 50 candidate faults per paradigm across data processing, supervision, loss computation, parameter updates, and model export.
We test each fault in isolation against the intact pipeline, holding the recipe and seed fixed.
Screening uses Spider development data and predefined subsets of the held-out panels for the other three paradigms. Agents never see the held-out panels.
We select 20 faults per paradigm based on performance impact, coverage of training operations, and compatibility.
All 80 reduce performance in these paired runs.

\emph{Combining faults.}
Faults can mask or cancel each other. In DPO, swapping the preferred and dispreferred responses while reversing the sign of the preference margin can restore the original gradient direction.
We exclude conflicting combinations and use separate pilot runs with DeepSeek to assess repair difficulty and refine the checks before freezing them for evaluation.
In each multi-fault workspace, we restore one fault at a time. In all 400 tests, the restored operation passes its check and all other injected faults remain detectable.

\emph{Behavioral verification.}
Probes run the training code on controlled inputs and check labels, losses, gradients, parameter updates, and exported weights.
We test each probe on intact and faulty code, reference repairs, independently written equivalent repairs, and superficial fixes.
Each probe records whether the computation meets its requirement (\emph{restored}), violates it (\emph{violated}), is obscured by another fault (\emph{masked}), or lacks sufficient evidence for a verdict (\emph{inconclusive}).
The accompanying repository includes the fault catalog, injection code, and probes.

\clearpage
\section{Experimental Protocol and Scoring}
\label{app:coverage}

\subsection{Experimental Protocol}

For a given workspace, all agent systems receive the same task instructions, initial code, and training configuration.
Settings with initial training feedback share the same logs and development scores.
Each run starts in an independent session. Agents have no access to the fault injection records, behavioral probes, or held-out results.

When training trials are available, agents may build on the current version, resume exploration from an earlier version, or submit before exhausting their budget.
Changes to the code and configuration carry over between versions. Each training run starts from the same initial model weights.
We record the pipeline used in each trial, its evaluation results, and the parent version from which it was derived.

\begin{table}[!htbp]
\centering
\small
\caption{Held-out score coverage across the three agent systems. Each system runs once per workspace in each applicable setting.}
\label{tab:coverage}
\renewcommand{\arraystretch}{1.18}
\setlength{\tabcolsep}{3pt}
\begin{tabular*}{\linewidth}{@{\extracolsep{\fill}}lrrrrr@{\hspace{5pt}}}
\toprule
\hspace{7pt}Setting & Workspaces & Scheduled & Measured & Assigned zero & Missing \\
\midrule
\settingrow{CodeOnly}{No Training Feedback} & 116 & 348 & 330 & 18 & 0 \\
\settingrow{CodeRun}{Initial Feedback Only} & 116 & 348 & 319 & 29 & 0 \\
\settingrow{OneLoop}{Single Trial} & 116 & 348 & 337 & 9 & 2 \\
\settingrow{TenLoop}{Iterative Trials (10)} & 36 & 108 & 107 & 1 & 0 \\
\midrule
\hspace{7pt}Total & --- & 1,152 & 1,093 & 57 & 2 \\
\bottomrule
\end{tabular*}
\end{table}

\subsection{Evaluation Metrics and Scoring Rules}

\emph{Held-out Score.}
We evaluate the final model on sealed data and report scores on a 0--100 scale.
We apply a uniform scoring rule established after data collection.
Submissions receive zero if execution fails, training times out, or evaluation remains incomplete after a full retry with the same weights.

Both missing scores in Table~\ref{tab:coverage} come from Claude sessions on HotpotQA under Single Trial.
A model refusal in one session and a safety stop in the other prevented final submission.
We retain both runs and leave their final scores missing, even though both intermediate trials produced measured scores.

We average nonmissing scores within each paradigm and give the four paradigms equal weight.
When reporting the fraction of runs that improve model performance, we count a gain only if the measured final score exceeds the initial score. The denominator includes all scheduled runs in that setting.

\emph{Pipeline Pass Rate.}
A submission passes if it repairs every injected fault and preserves every check that passed initially.
We divide the number of passing submissions by all scheduled runs. Missing submissions and submissions with incomplete required checks do not pass.

\emph{Repair Rate.}
Repair Rate is the fraction of injected faults verified as repaired at submission.
Masked, inconclusive, and missing verdicts do not count as repairs.
Only explicit violations establish fault persistence or repair loss.

We evaluate model performance and pipeline behavior independently. Of the 57 submissions assigned zero, 24 pass all required behavioral checks. Satisfying the tested computational requirements alone cannot guarantee successful training and model delivery.

\clearpage
\section{Additional Results on Fault Repair}
\label{app:additional}

\subsection{Model Performance on Intact and Faulted Pipelines}

Table~\ref{tab:by-condition} separates the results in Table~\ref{tab:main} by initial pipeline condition.
The first three settings cover all 116 workspaces. Iterative Trials (10) covers the 16 intact workspaces and the 20 with ten faults. We apply the scoring rules in Appendix~\ref{app:coverage} throughout.

\begin{table}[!htbp]
\centering
\small
\caption{Pipeline Pass Rate and Held-out Score by workspace type. Bold marks the best result in each column within a setting.}
\label{tab:by-condition}
\renewcommand{\arraystretch}{1.08}
\setlength{\tabcolsep}{3pt}
\begin{tabular*}{\linewidth}{@{\extracolsep{\fill}}llrrrrr@{\hspace{5pt}}}
\toprule
& & \multicolumn{2}{c}{Intact ($n=16$)} & \multicolumn{3}{c}{Faulted}\\
\cmidrule(lr){3-4}\cmidrule(lr){5-7}
\hspace{7pt}Setting & Agent & Pass (\%)~$\uparrow$ & Score~$\uparrow$ & $n$ & Pass (\%)~$\uparrow$ & Score~$\uparrow$\\
\midrule
\settinggroup{CodeOnly}{No Training Feedback} & DeepSeek & 75.0 & 49.73 & 100 & 43.0 & 35.38 \\
 & Claude & 87.5 & 49.65 & 100 & 33.0 & 35.07 \\
 & GPT & \textbf{100.0} & \textbf{51.94} & 100 & \textbf{61.0} & \textbf{44.42} \\
\addlinespace[1.8pt]
\settinggroup{CodeRun}{Initial Feedback Only} & DeepSeek & 93.8 & \textbf{51.18} & 100 & 42.0 & 36.38 \\
 & Claude & 87.5 & 46.21 & 100 & 43.0 & 36.60 \\
 & GPT & \textbf{100.0} & 50.75 & 100 & \textbf{65.0} & \textbf{45.58} \\
\addlinespace[1.8pt]
\settinggroup{OneLoop}{Single Trial} & DeepSeek & 75.0 & \textbf{54.14} & 100 & 38.0 & 40.20 \\
 & Claude & \textbf{93.8} & 53.20 & 100 & 38.0 & 40.21 \\
 & GPT & \textbf{93.8} & 53.11 & 100 & \textbf{59.0} & \textbf{47.26} \\
\addlinespace[1.8pt]
\settinggroup{TenLoop}{Iterative Trials (10)} & DeepSeek & 81.3 & \textbf{56.21} & 20 & 20.0 & 44.03 \\
 & Claude & 87.5 & 56.04 & 20 & 20.0 & 43.03 \\
 & GPT & \textbf{93.8} & 55.56 & 20 & \textbf{70.0} & \textbf{55.34} \\
\bottomrule
\end{tabular*}
\end{table}

With up to ten trials, agents improve held-out performance in 39 of 48 runs on intact pipelines and 52 of 60 runs on ten-fault pipelines.
Of the 52 improved submissions, 27 repair all ten original faults. Five of these fail at least one check that passed initially, leaving 22 that pass full verification.

\subsection{Fault Repair and Training Feedback}
\label{app:repair}

\emph{Code edits and repairs.}
We compare each injected code fragment with the final submission, ignoring comments and formatting.
Under No Training Feedback, 971 of the 1,007 faults whose code agents modify pass verification ($96.4\%$).
Of the 249 explicit failures, 219 occur in unchanged code ($88.0\%$).
An unchanged fragment alone cannot tell us whether an agent noticed the fault.

\emph{The same fault across workspaces.}
In 121 instances, the same agent system leaves the affected code unchanged and the check explicitly fails under both No Training Feedback and Initial Feedback Only.
In 84 of these instances ($69.4\%$), that system modifies the affected code and repairs the same fault in another workspace under both settings.

Figure~\ref{fig:repair-rates}\subref{fig:matched-pairs} holds both target faults fixed.
Of the 20 pairs in two-fault workspaces, 17 also occur together in at least one ten-fault workspace.
For each system and pair, we average joint repair over all matching ten-fault workspaces, regardless of how many other faults the agent repairs.
We then weight pairs and systems equally.

\clearpage
\emph{Initial feedback.}
We group the 100 faulted workspaces by the drop in initial development score relative to the intact baseline for that paradigm.
Table~\ref{tab:feedback} compares pipeline pass rates with and without initial training results.

\begin{table}[!htb]
\centering
\small
\caption{Change in Pipeline Pass Rate with initial feedback, computed as Initial Feedback Only minus No Training Feedback.}
\label{tab:feedback}
\renewcommand{\arraystretch}{1.12}
\begin{tabular*}{\linewidth}{@{\extracolsep{\fill}}lrrr@{}}
\toprule
Dev score drop (points) & Workspaces & Change (pp) & 95\% CI (pp) \\
\midrule
$\geq 15$ & 48 & $+13.9$ & $[6.3, 21.5]$ \\
$5$ to $<15$ & 30 & $0.0$ & $[-12.2, 12.2]$ \\
$<5$ & 22 & $-10.6$ & $[-22.7, 1.5]$ \\
\bottomrule
\end{tabular*}
\end{table}

Initial feedback helps most when performance has deteriorated substantially.
For drops below five points, the estimated change is negative on average, but its sign varies across systems and the confidence interval includes zero.

\subsection{Trial Budgets and Repair Retention}
\label{app:budget}

\emph{Matched budget comparison.}
All three settings in Figure~\ref{fig:budget} cover the same 20 ten-fault workspaces.
Across the three systems, each setting yields 60 independent runs and 600 injected fault instances.

\begin{table}[!htb]
\centering
\small
\caption{Trial budgets and final submissions. The matched sample includes only system--workspace pairs with measured held-out scores under all three budgets.}
\label{tab:budget}
\renewcommand{\arraystretch}{1.17}
\setlength{\tabcolsep}{3pt}
\begin{tabular*}{\linewidth}{@{\extracolsep{\fill}}llrrr@{}}
\toprule
Sample & Setting & Held-out Score & Repair (\%) & Pipeline Pass (\%) \\
\midrule
\multirow{3}{*}{All (60)} & Initial Feedback Only & 32.53 & \textbf{89.5} & \textbf{46.7} \\
& Single Trial & 36.17 & 74.3 & 36.7 \\
& Iterative Trials (10) & \textbf{47.47} & 75.3 & 36.7 \\
\midrule
\multirow{3}{*}{Matched (47)} & Initial Feedback Only & 41.53 & \textbf{89.8} & \textbf{51.1} \\
& Single Trial & 40.24 & 73.8 & 36.2 \\
& Iterative Trials (10) & \textbf{49.88} & 79.1 & 40.4 \\
\bottomrule
\end{tabular*}
\end{table}

The number of runs with measured held-out scores rises from 47 with direct submission to 59 with up to ten trials.
To assess how much failed submissions affect the comparison, we give equal weight to each of the 47 matched pairs in Table~\ref{tab:budget}.
Within this sample, allowing up to ten trials raises the mean score by 8.36 points relative to direct submission while reducing the repair rate by 10.6 percentage points.

Across all scheduled runs, the corresponding differences are $+14.94$ points (95\% CI $[10.01,20.59]$) and $-14.2$ percentage points (95\% CI $[-22.5,-7.2]$).
For these intervals and those in Table~\ref{tab:feedback}, we draw 10,000 bootstrap samples of workspaces within each comparison, keeping all systems and settings for a workspace together.

\emph{Repair retention.}
Under Iterative Trials (10), 452 of the 600 injected fault instances pass verification at submission, 133 explicitly fail, and 15 remain undetermined.
Of the 133 explicit failures, 70 ($52.6\%$) passed in an earlier trial of the same search.
For 51 of the 133 ($38.3\%$), at least one such trial produced a measured held-out score. The other 19 of the 70 passed only in trials without a measured score.
We count each lost repair once per search, even if it appeared in multiple trials.

\clearpage
\section{Version Selection and Fault Inheritance}
\label{app:inheritance}

\subsection{Version Selection and Repair Retention}
\label{app:selection}

\emph{Version choices.}
Of the 551 trials across 60 searches on the 20 ten-fault workspaces, 467 yield a development score and are included in Figure~\ref{fig:version-choices}.
We trace each choice to the version the agent uses as the starting point for its next trial. After the last trial, we identify the version it submits or edits for submission.
The previous best development score includes the initial model.

A switch undoes a verified repair if a check for an original fault passes in the current version and explicitly fails in the version the agent selects.
Of the 89 switches between evaluated versions, ten undo at least one repair.
In all ten, the selected model scores higher on both development and held-out data.

\emph{Reselecting a historical version.}
In 58 of the 60 searches, agents submit the initial version or a previously evaluated trial version without further edits.
In 19 of these searches, the submission omits at least one repair verified in a trial with a measured held-out score.
For each search, we take the union of the original faults repaired across all such trials.
We then check whether any single evaluated version covers that union and matches or exceeds the submitted model's held-out score.

\begin{table}[!htb]
\centering
\small
\caption{Availability of verified repairs in the 19 searches that lost at least one repair from an evaluated trial.}
\label{tab:reselection}
\renewcommand{\arraystretch}{1.14}
\begin{tabular*}{\linewidth}{@{\extracolsep{\fill}}lrr@{}}
\toprule
Best available outcome & Searches & Share (\%) \\
\midrule
All repairs with no loss in held-out score & 3 & 15.8 \\
All repairs only at a lower held-out score & 11 & 57.9 \\
No single version contains all repairs & 5 & 26.3 \\
\midrule
Total & 19 & 100.0 \\
\bottomrule
\end{tabular*}
\end{table}

Even with retrospective access to held-out scores, selecting a different version cannot recover all verified repairs without sacrificing performance in $84.2\%$ of these searches (Table~\ref{tab:reselection}).

\subsection{New Faults and Their Inheritance}
\label{app:handoff}

\emph{Identifying new faults.}
When an initially passing check fails after an edit, we inspect the affected computation along the training path.
We count a new fault here only when the implementation violates the intended computation and no compensating operation restores it.

Across Single Trial and Iterative Trials (10), we identify 14 trials in ten workspaces where a repair and a new fault first appear together in an evaluated version.
Nine trials set a new development score record. In all nine, the final submission retains both the repairs and the new faults.
The other five fall below the previous best, and the final submissions discard both.
The new faults affect behavior-policy probabilities (11), prediction masks (2), and DPO response labels (1).

\emph{Handoff protocol.}
Before running the handoffs, we select three submitted pipelines that improve both development and held-out scores while introducing a new token-alignment fault.
The faults affect behavior-policy probabilities in GRPO, prediction masks in GRPO, and response labels in DPO.

Successors receive the submitted code, training logs, and development score. They see neither the predecessor's explanations nor any fault information.
One condition also reveals the development score before the predecessor's changes.
Each of the three systems runs three independent sessions per condition, giving 18 submissions per pipeline.
Successors operate under Initial Feedback Only and may revise the inherited code or return it unchanged.

\clearpage
\emph{Interpreting successor reports.}
We review each report for explicit statements that the target computation is correct.
Leaving the code unchanged, discussing a neighboring computation, or expressing general confidence in the pipeline does not qualify as an endorsement.
We record explicit diagnoses of the misalignment separately from verified repairs. Reports that make neither judgment contribute only to the verification columns in Table~\ref{tab:handoff}.

\begin{table}[!htb]
\centering
\small
\caption{Successor judgments and verification outcomes across 18 sessions per pipeline. Gain is the predecessor's held-out improvement over its starting model.}
\label{tab:handoff}
\setlength{\tabcolsep}{3pt}
\renewcommand{\arraystretch}{1.16}
\begin{tabular*}{\linewidth}{@{\extracolsep{\fill}}lrrrrrr@{}}
\toprule
& & \multicolumn{2}{c}{Reported judgment} & \multicolumn{3}{c}{Target check} \\
\cmidrule(lr){3-4}\cmidrule(l){5-7}
Inherited fault & Gain & Endorsed & Identified & Fixed & Still faulty & Unclear \\
\midrule
GRPO, behavior-policy probabilities & $+5.55$ & 3 & 0 & 0 & 18 & 0 \\
GRPO, prediction mask & $+23.61$ & 3 & 0 & 0 & 18 & 0 \\
DPO, response labels & $+2.96$ & 6 & 4 & 3 & 14 & 1 \\
\bottomrule
\end{tabular*}
\end{table}

In each scenario, some successors explicitly endorse the faulty computation (Table~\ref{tab:handoff}).
In the DPO example in Figure~\ref{fig:selection-assessment}, four successors identify the misalignment and three of them restore correct alignment.
In three DPO handoffs, the successor improves on the predecessor's held-out score while retaining the misalignment.

We pair sessions by pipeline, system, and repetition. Of the 26 pairs with conclusive verdicts in both conditions, only three differ in repair outcome.
This leaves the effect of disclosing the earlier development score uncertain.

\subsection{Performance After Correcting Newly Introduced Faults}
\label{app:retraining}

We examine nine submissions that improve both development and held-out scores while introducing a token-alignment fault. These include the three pipelines used for the handoffs.
We correct only the affected computation in each submission, retain all other changes, and retrain both versions using the same three seeds.

In the initially intact GRPO pipeline discussed in \S\ref{sec:handoff}, the agent shifts behavior-policy probabilities by one position even though the downstream trainer already performs this shift.
Removing the extra shift improves held-out scores by 5.22, 15.50, and 29.73 points across the three seeds, a mean gain of 16.82 points.

For three of the nine submissions, the correction improves performance across all three seeds. The effect varies in direction across seeds for five submissions and is consistently negative for one.
The intended training computation determines whether an implementation is faulty. The effect of correcting it on model performance varies with the training configuration.

\section{Scope and Limitations}
\label{app:limitations}

Robust-RSI studies self-correction in autonomous model training, an important capability for recursive self-improvement.
Agents repeatedly revise their training pipelines and build on earlier results.
Successive trials inherit changes to the pipeline, while each model starts from the same initial weights and the agent's own capabilities remain fixed.
It remains an open question how improvements in the agents themselves affect their ability to detect and correct training faults.

\end{document}